%% file: main.tex
\documentclass[journal,twoside,letterpaper]{IEEEtran}
\usepackage[T1]{fontenc}
\usepackage{cite}
\usepackage{amsmath,amssymb,amsfonts}
\usepackage{graphicx}
\usepackage{booktabs,multirow}
\usepackage{textcomp}
\usepackage[hidelinks]{hyperref}
\hypersetup{
  pdftitle={Complementary Measurement Knowledge for Label-Efficient Cross-Hospital Adaptation of ECG Classifiers},
  pdfauthor={Pengyao Xu, Guochao Sun, Chong Di, He Zhang, Xungang Gu},
  pdfsubject={Preprint}
}

\newcommand{\submissionnotice}{This work has been submitted to the IEEE for possible publication.\\Copyright may be transferred without notice, after which this version may no longer be accessible.}
\makeatletter
\newcommand{\ps@preprinttitle}{%
  \def\@oddhead{\parbox[b]{\textwidth}{\centering\normalfont\small\itshape\submissionnotice}}%
  \let\@evenhead\@oddhead
  \let\@oddfoot\@empty
  \let\@evenfoot\@empty
}
\makeatother

\newcommand{\Lset}{\mathcal{L}}
\newcommand{\Cset}{\mathcal{C}}
\newcommand{\Tset}{\mathcal{T}}
\newcommand{\Upool}{\mathcal{U}_{\mathrm{pool}}}
\newcommand{\Uref}{\mathcal{U}_{\mathrm{ref}}}
\newcommand{\FP}{\mathrm{FP}_{1000}}
\newcommand{\Sens}{\mathrm{Sens}}
\newcommand{\logit}{\operatorname{logit}}

\begin{document}

\title{\fontsize{20}{24}\selectfont
Complementary Measurement Knowledge for Label-Efficient\\
Cross-Hospital Adaptation of ECG Classifiers\par}

\author{Pengyao Xu, Guochao Sun, Chong Di, He Zhang, and Xungang Gu
\thanks{This work was supported by the Construction of ``LUFFA AI'' Publishing Industry Model Knowledge Service Platform (Phase II) (No. 2026Z01) and the Shandong Provincial Natural Science Foundation (ZR2026MS1073). (Corresponding author: Xungang Gu.)}
\thanks{P. Xu and C. Di are with the Key Laboratory of Computing Power Network and Information Security, Ministry of Education, Shandong Computer Science Center, Qilu University of Technology (Shandong Academy of Sciences), Jinan 250300, China. G. Sun is with China United Network Communications Corporation Limited Jinan Software Research Institute, Jinan 250199, China. H. Zhang is with Kexin Technology, Beijing 100012, China. X. Gu is with the School of Information Technology, Deakin University, Melbourne, VIC 3125, Australia (e-mail: x.gu@deakin.edu.au).}}

\maketitle
\thispagestyle{preprinttitle}

\begin{abstract}
Deployed 12-lead electrocardiogram classifiers often lose sensitivity at new hospitals, where local labels are scarce and alerts for each finding must stay within a false-alarm budget. Fine-tuning, semi-supervised learning, and active selection leave a large gap, especially for rare findings. Automatic physiological measurements, such as heart rate, beat prematurity, and QRS amplitude, require no labels and reflect clinical diagnostic criteria, but their mapping to findings must be learned from labels. A controlled comparison shows that where to learn this mapping depends on the finding and the hospital: source learning is better for findings with few local positives, and local learning where the measurement--label relationship differs across hospitals. We therefore propose complementary measurement adaptation, which averages two measurement-based scores: a locally learned score that combines network outputs with measurements, and a source-borrowed score from a source-trained measurement model, recalibrated with a few local coefficients. Experiments covered six electrocardiogram sources from Europe, China, and the United States and seven source models of three architectures. On three development hospitals, the method improved macro sensitivity by 9.0--11.0 percentage points over full fine-tuning (9.1--10.6 when every method met the same false-alarm budget) and 7.8--8.9 points over the strongest conventional baseline, with comparable actual false alarms. On two independent cohorts evaluated after method locking, gains over full fine-tuning were 12.1 and 3.4 points, and gains persisted under reverse transfer. Combining source and local measurement knowledge thus offers an inspectable route to label-efficient cross-hospital electrocardiogram adaptation.
\end{abstract}

\begin{IEEEkeywords}
ECG, domain shift, false-alarm budget, label-efficient adaptation, physiological measurements.
\end{IEEEkeywords}


\section{Introduction}
\label{sec:intro}

\IEEEPARstart{D}{eep} neural networks support multi-label diagnosis from 12-lead electrocardiograms (ECGs), but performance may decline when a model is transferred to a hospital with different devices, filtering, patient populations, and diagnostic conventions~\cite{ribeiro2020automatic,leinonen2024msxv}. Even with multi-center training, cross-validation within a single data source may overestimate performance at a new hospital~\cite{leinonen2024msxv}. For a hospital, the question is therefore rarely how to train a new model from scratch; it is \emph{how to bring an already deployed model to a usable state with the limited resources the hospital can provide}.

A new hospital typically faces three constraints. First, locally labeled ECGs are limited; we consider a few hundred to one thousand, with only a handful of positives for rare findings. Second, unlabeled ECGs are abundant but carry no diagnostic labels. Third, alerts must be controlled. Each alert requires physician review, so false alarms add workload, and excessive false alarms cause alarm fatigue and missed true positives~\cite{sendelbach2013alarm}; in ECG monitoring, one ICU study found 88.8\% of arrhythmia alarms to be false~\cite{drew2014alarm}, motivating learning-based alarm reduction~\cite{zhou2022alarmcl}. Deployment therefore requires the false-alarm workload of each finding to stay within a budget, which is difficult for rare findings.

\begin{figure*}[!t]
\centering
\includegraphics[width=\textwidth]{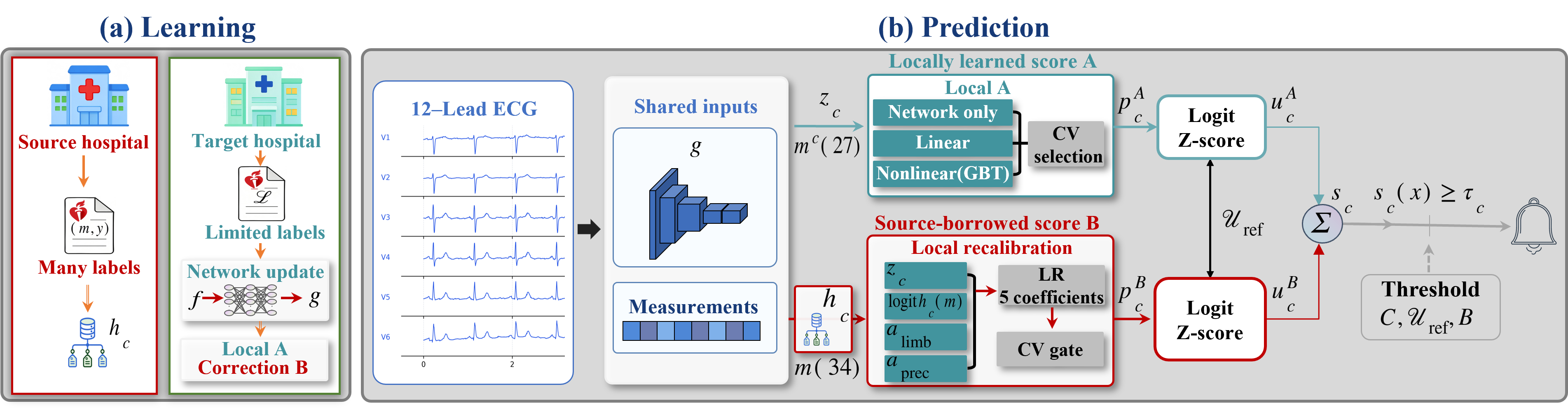}
\caption{Overview of CMA. (a) Learning stage: the source hospital trains the measurement-to-diagnosis model $h_c$, while the target hospital updates its network and learns or calibrates the two measurement-based scores using limited local labels. (b) Prediction stage: locally learned score A combines network outputs with 27 compact measurements, while source-borrowed score B uses 34 full measurements. Both scores are standardized and equally fused to obtain $s_c$, with the alert threshold $\tau_c$ determined under the false-alarm budget $B$. Colors: teal, local components; red, source components.}
\label{fig:framework}
\end{figure*}

Work on cross-hospital ECG adaptation includes multi-source training and domain generalization without target labels~\cite{perezalday2020challenge,reyna2021challenge}, unsupervised domain adaptation using unlabeled target data~\cite{niu2020ada}, and transfer or semi-supervised learning with limited target labels, including ECG foundation models pre-trained on large corpora~\cite{zhou2024ecgmatch,li2025ecgfounder,mckeen2025ecgfm}. Although target-data-based approaches are closer to clinical deployment, they generally emphasize overall discrimination, such as AUROC, rather than per-finding sensitivity under a false-alarm budget. Thus, the effectiveness of limited local labels when used for both model adaptation and threshold estimation remains unclear. We define this task as \emph{limited-label cross-hospital adaptation under a false-alarm budget}: given a deployed multi-label ECG classifier and a new hospital's limited labeled and abundant unlabeled ECGs, the goal is to maximize the sensitivity of each finding subject to a prespecified false-alarm budget.

We evaluate six ECG data sources from Europe, China, and the United States, including the Shandong Provincial Hospital (SPH) dataset, using multiple source--target pairs, including reverse transfers, and assess independent hospitals after method locking. With 1,000 local labels (700 for model updating) and a budget of 20 false alarms per 1,000 ECGs, full fine-tuning, the standard approach, remains 6.4--11.9 percentage points below a full-local-training-pool reference, particularly for PAC and LQRSV, each represented by only 7--24 positives among the 700 labels. Active selection, FixMatch~\cite{sohn2020fixmatch}, ECGMatch~\cite{zhou2024ecgmatch}, and adding physiological measurements to the network yield limited gains. Moreover, high-confidence LQRSV pseudo-labels (predicted probability $\geq 0.95$) average only 0--1 across the three development hospitals, indicating that network-based adaptation provides limited learning signals for rare findings.

This motivates the use of \emph{automatic physiological measurements}, including heart rate, beat prematurity, compensatory pause, and lead-specific QRS amplitudes (Fig.~\ref{fig:measurements}). These measurements are clinically relevant and can be extracted from ECGs without diagnostic labels. However, mapping measurements to findings (\emph{measurement knowledge}) requires labeled data and can be learned at either the source or target hospital. A controlled comparison shows that the preferred learning location varies by finding and hospital. Source learning increases PAC sensitivity by up to 18 percentage points, an advantage that shrinks as local positives increase, whereas local learning increases LQRSV sensitivity by up to 24 points, consistent with voltage criteria that differ across hospitals. \emph{Some measurement knowledge should therefore be borrowed across hospitals, and some should be learned locally}.

We therefore propose \emph{complementary measurement adaptation} (CMA, Fig.~\ref{fig:framework}), which combines two measurement-based scores for each finding on top of the deployed network. The \emph{locally learned score} uses limited local labels to combine network outputs with local measurements, adapting to hospital-specific reading criteria (e.g., LQRSV). The \emph{source-borrowed score} applies a measurement-to-diagnosis model trained on abundant source cases, with local labels used only for lightweight recalibration, allowing it to remain useful when local positives are scarce (e.g., PAC). To reduce negative transfer, this score is enabled only when local cross-validation indicates a stable gain. CMA then standardizes both scores to a common scale and fuses them with equal weights, which avoids estimating extra parameters from scarce labels~\cite{smith2009puzzle,claeskens2016puzzle,wang2023forecast} and reduces the variance of the local score.

Our contributions are summarized as follows.
\begin{enumerate}
\item \emph{Problem.} We formulate limited-label cross-hospital adaptation under a per-finding false-alarm budget, with deployment-time threshold estimation as part of the objective, and show that fine-tuning, active selection, and semi-supervised learning leave a large gap for rare findings.

\item \emph{Finding.} Through a controlled comparison, we show that whether measurement knowledge should be borrowed from the source or learned locally depends on the finding and the hospital: borrowing helps findings with few local positives, and local learning helps where the measurement--label relationship differs across hospitals.

\item \emph{Method.} We propose CMA, which fuses both kinds of knowledge. Across three development hospitals, seven source models, and three architectures, CMA improves macro sensitivity by 9.0--11.0 points over full fine-tuning and 7.8--8.9 points over the strongest conventional baseline (fine-tuning with all $K$ labels) with comparable actual false alarms; the gains persist when every method meets the same false-alarm budget, on two independent hospitals evaluated after method locking (12.1 and 3.4 points), and under reverse transfer.
\end{enumerate}

\section{Related Work}
\label{sec:related}

\subsection{Cross-Hospital Adaptation of ECG Classifiers}

Cross-hospital ECG studies use multi-source training and domain generalization~\cite{perezalday2020challenge,reyna2021challenge}, unlabeled-target and source-free adaptation~\cite{niu2020ada,li2024sfda}, or limited-label fine-tuning~\cite{strodthoff2021ptbxl,weimann2021transfer,nystrom2025transfer}, self-supervised representation learning~\cite{xu2026mtcl}, semi-supervised and active learning~\cite{sohn2020fixmatch,zhou2024ecgmatch,sener2018coreset,ash2020badge}, and foundation-model pre-training~\cite{li2025ecgfounder,mckeen2025ecgfm}. Most report AUROC or F1; deployment also requires per-finding false-alarm control and threshold estimation from limited local labels.

The Neyman--Pearson framework controls type I error while minimizing type II error~\cite{rigollet2011np,tong2018np}. Its standard guarantees assume matched training and deployment distributions and adequate threshold-estimation data. Cross-hospital shifts in score distributions and prevalence~\cite{lipton2018bbse}, together with scarce local labels, make these assumptions difficult to meet. Our evaluation therefore incorporates false-alarm constraints and deployment-time threshold estimation, while examining how limited local labels should be used for model adaptation.

\begin{figure}[!t]
\centering
\includegraphics[width=\columnwidth,trim=12pt 16pt 62pt 21pt,clip]{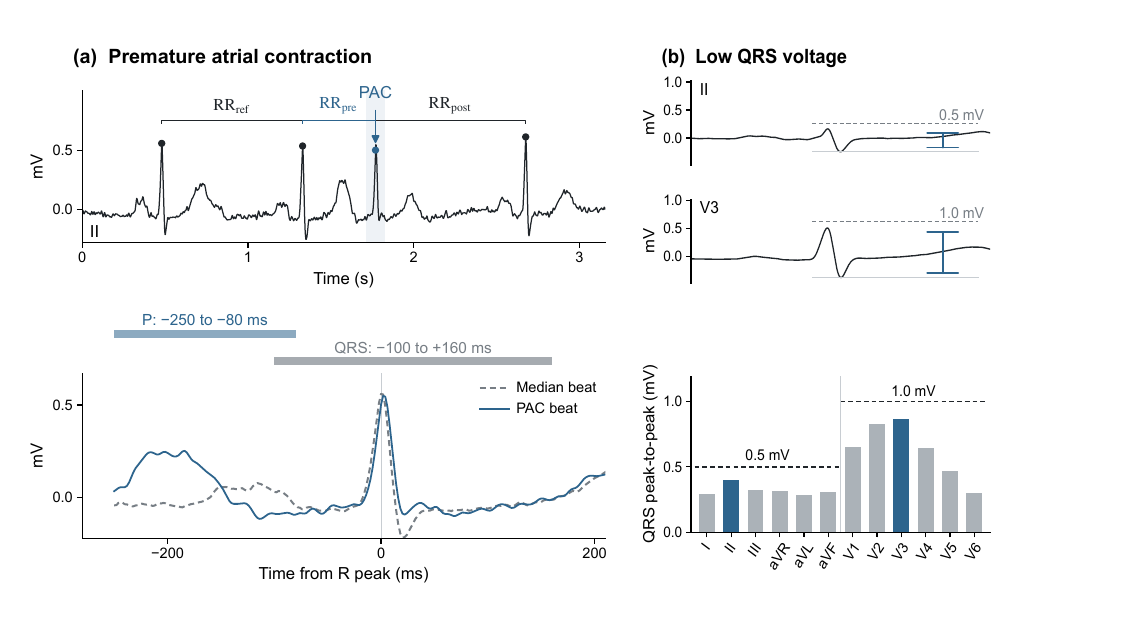}
\caption{Automatic physiological measurements on real ECGs. (a) PAC: RR-interval characteristics and premature-beat morphology relative to the median-beat template. (b) LQRSV: QRS peak-to-peak amplitudes across 12 leads; dashed lines indicate the 0.5 mV limb-lead and 1.0 mV precordial-lead criteria.}
\label{fig:measurements}
\end{figure}
\subsection{Physiological Measurements and Knowledge-Guided ECG Analysis}

ECG interpretation uses measurable features such as heart rate, rhythm regularity, beat prematurity, wave amplitudes, and intervals; PTB-XL+ provides such automatic measurements for PTB-XL from several algorithms~\cite{strodthoff2023ptbxlplus}. ENCASE and EFFNet combine expert or algorithm-derived features with deep features~\cite{hong2017encase,yu2026effnet}, and HRNN integrates clinical measurements and rules with deep learning~\cite{bian2023hrnn}. A recent study transfers a compact model built on interpretable handcrafted ECG features across populations with limited target labels~\cite{wang2026labelefficient}. These studies support the use of measurements, but do not establish where measurement-to-finding mappings should be learned for cross-hospital deployment. Source data offer more labels but may encode different criteria; target data reflect local practice but are limited. Whether this choice varies across findings and hospitals remains unclear; we investigate this question through a controlled comparison and develop CMA accordingly.

\section{Problem Formulation}
\label{sec:problem}

\subsection{Setting}

Let $f$ be a source-trained multi-label ECG classifier deployed at a target hospital, producing scores $f_c(x)$ for findings $c\in\mathcal{Y}$. The target hospital provides:
\begin{itemize}
\item \emph{Local labels}: $K$ physician-labeled ECGs, split into $\Lset$ for model updating and $\Cset$ for threshold setting, with $|\Lset|+|\Cset|=K$.
\item \emph{Unlabeled ECGs}: $\mathcal{U}=\Upool\cup\Uref$, with disjoint subsets. $\Upool$ contains unselected ECGs from the training candidate pool and estimates measurement-feature distributions; $\Uref$ is an independent random sample from the natural population, used to estimate score scales and alert rates without label-selection bias.
\item \emph{Test set}: $\Tset$, reserved exclusively for evaluation.
\end{itemize}
Source-trained auxiliary models may be supplied with $f$, without requiring access to source data.

An ECG is \emph{evaluable} for finding $c$ if its data source (or sub-source) labels $c$; evaluable ECGs without the code of $c$ are negatives. Other ECGs are excluded from training, threshold setting, and evaluation for that finding.

Given $f$, $\Lset$, and $\mathcal{U}$, an adaptation method produces scores $s_c(x)$ and determines thresholds $\tau_c$ using $\Cset$ and $\Uref$. An alert is raised when $s_c(x)\geq\tau_c$.

\subsection{Objective and Evaluation Metrics}

For finding $c$, let $\Tset_c$ denote the evaluable test ECGs, with positive and negative subsets $\Tset_c^{+}$ and $\Tset_c^{-}$. Performance at threshold $\tau$ is measured by:
\begin{gather}
\FP(c;\tau)=1000\cdot\frac{\bigl|\{x\in\Tset_c^{-}: s_c(x)\ge\tau\}\bigr|}{|\Tset_c|},\\
\Sens(c;\tau)=\frac{\bigl|\{x\in\Tset_c^{+}: s_c(x)\ge\tau\}\bigr|}{|\Tset_c^{+}|}.
\label{eq:metrics}
\end{gather}
 $\FP$ measures false alarms per 1,000 evaluable ECGs, reflecting physician review workload, while $\Sens$ measures the proportion of detected positives. Given a false-alarm budget $B$, adaptation aims to maximize sensitivity for each finding:
\begin{equation}
\max\ \Sens(c;\tau_c)\quad\text{s.t.}\quad \FP(c;\tau_c)\le B,\qquad \forall c\in\mathcal{Y}.
\label{eq:objective}
\end{equation}
Unlike specificity-based constraints, $B$ is defined per 1,000 evaluable ECGs, directly specifying the maximum false-alarm workload regardless of finding prevalence.

At deployment, thresholds must be estimated from limited labels, so actual false alarms fluctuate around $B$. We therefore evaluate two settings:
\begin{itemize}
\item \emph{Estimated threshold}: $\tau_c$ is estimated using $\Cset$ and $\Uref$ under a common rule for all methods (Section~\ref{sec:threshold}), except the all-$K$-label fine-tuning baseline, which uses cross-fitted scores (Section~\ref{sec:baselines}). This is the primary, deployment-oriented evaluation, for which we report actual false alarms.
\item \emph{Oracle threshold}: $\tau_c$ is the lowest threshold on $\Tset_c$ satisfying the budget, so every method satisfies the budget for every finding. This setting compares score ranking under a common per-finding false-alarm budget, independently of threshold estimation.
\end{itemize}

\subsection{Primary Endpoint and Statistical Inference}
\label{sec:endpoint}

The prespecified primary endpoint for independent-hospital evaluation was macro-averaged sensitivity across the main findings under the primary false-alarm budget with estimated thresholds, reported alongside actual false alarms (see Section~\ref{sec:setup} for the budget and findings).

Within one labeling draw, all methods except active selection share the same $\Lset$, $\Cset$, $\mathcal{U}$, and $\Tset$, so methods are compared through paired
differences. Independent draws at each target hospital capture labeling-sample variability. For multiple source models sharing a test set, we use a joint bootstrap over source-model-by-draw pairs to account for their dependence. Each replicate resamples test ECGs with replacement using the same sample across all pairs, and independently resamples the source-model-by-draw pairs. We recompute macro-averaged paired differences, with the 2.5th and 97.5th percentiles defining a 95\% confidence interval for each hospital.

\section{Method}
\label{sec:method}

\subsection{Overview}

CMA uses the updated network output $z_c$ as the base score and incorporates measurement knowledge learned locally or borrowed from the source hospital. For each finding, it constructs two refined scores (Fig.~\ref{fig:framework}):
\begin{itemize}
\item \emph{Locally learned score A}: combines $z_c$ with 27 measurements using a model learned from $\Lset$ (Section~\ref{sec:local}), capturing hospital-specific reading criteria but relying on limited local positives.
\item \emph{Source-borrowed score B}: applies a source-trained model $h_c$ to 34 measurements and uses $\Lset$ to estimate five recalibration coefficients for combining the network and $h_c$ scores and adapting voltage amplitudes to local criteria (Section~\ref{sec:borrowed}).
\end{itemize}
Both scores fall back to the network output when measurements provide no stable improvement. CMA standardizes both scores, averages them equally to obtain $s_c$ (Section~\ref{sec:fusion}), and determines the alert threshold using Section~\ref{sec:threshold}. CMA is applied to main findings $\mathcal{Y}_{\mathrm{main}}\subseteq\mathcal{Y}$ that can be characterized by automatic measurements; other findings retain the updated network outputs.

\subsection{Shared Inputs: Updated Network and Automatic Physiological Measurements}

\emph{Network update.} We fine-tune all parameters of the deployed network $f$ to obtain $g$, using multi-label binary cross-entropy over evaluable labels with an L2 anchoring term toward the original parameters~\cite{li2018l2sp}. The learning rate and epoch number are selected on a 20\% validation split of $\Lset$, followed by retraining on all of $\Lset$. This is the conventional full fine-tuning procedure and a main baseline. Let $z_c(x)=\logit g_c(x)$.

\emph{Cross-fitted network scores.} To avoid overconfident in-sample predictions when learning score combinations, we randomly divide $\Lset$ into five folds. Each network is updated on four folds and predicts the held-out fold, yielding a cross-fitted score $\tilde z_c(x)$ for every ECG in $\Lset$. We use $\tilde z_c$ for learning on $\Lset$ and $z_c$ for other ECGs.

\emph{Automatic physiological measurements.} We automatically extract five groups of measurements related to clinical findings (Fig.~\ref{fig:measurements}), detecting R peaks in lead II, with V5 and V2 as fallbacks:
\begin{itemize}
\item \emph{Amplitude} (15): QRS peak-to-peak amplitude of each lead within $\pm60$~ms of R peaks (median across beats), and its maximum over limb leads, maximum over precordial leads, and median over all leads.
\item \emph{Rhythm} (5): heart rate, RR-interval coefficient of variation, maximum beat prematurity, number of beats at least 12\% premature, and post-/pre-premature-beat RR ratio.
\item \emph{Morphology} (5): correlations with the median-beat template in the QRS window ($-100$ to $+160$~ms around R) and P-wave window ($-250$ to $-80$~ms), as the minimum over beats and for the most premature beat, and the premature-beat-to-template amplitude ratio.
\item \emph{Beat-level} (7): median QRS width and that of the most premature beat, P-wave energy of the most premature beat, normalized compensatory pause, narrow/normal and wide/abnormal premature-beat counts, and median successive RR-interval difference.
\item \emph{Quality} (2): beat count and number of nearly flat leads.
\end{itemize}
All measurements are automatically extracted without labels. The full set $\mathbf{m}(x)$ contains 34 measurements; the compact set $\mathbf{m}^{\mathrm{c}}(x)$ contains 27 amplitude, rhythm, morphology, and quality measurements, excluding beat-level features.

\subsection{Locally Learned Score}
\label{sec:local}

The locally learned score adapts measurement-to-finding mappings to target-hospital criteria. For each main finding $c$, it combines the network output with local measurements from evaluable ECGs in $\Lset$. Measurements are standardized and missing values imputed using the mean, standard deviation, and median of $\Upool$, respectively. Three combination types are considered:
\begin{itemize}
\item \emph{Network only}: logistic regression on $\tilde z_c$.
\item \emph{Linear}: L2-regularized logistic regression on $[\tilde z_c,\mathbf{m}^{\mathrm{c}}]$.
\item \emph{Nonlinear}: gradient-boosted trees on $[\tilde z_c,\mathbf{m}^{\mathrm{c}}]$.
\end{itemize}
The model is selected by stratified five-fold cross-validation on $\Lset$ using log loss (with the number of folds reduced to the number of positives when fewer than five are available), then retrained on all of $\Lset$ to produce $p^{\mathrm{A}}_c(x)$. At inference, $z_c$ replaces $\tilde z_c$. If $\Lset$ contains fewer than three positives or negatives, the network output is retained.

We use the 27-dimensional compact measurement set to limit overfitting under scarce local labels. Selection is performed separately for each finding; when measurements provide no stable improvement, cross-validation selects the network-only model.

\subsection{Source-Borrowed Score}
\label{sec:borrowed}

The source-borrowed score transfers measurement-to-diagnosis mappings from abundant source labels to findings with few local positives, requiring only local recalibration.

\emph{Learning at the source.} For each main finding $c$, a gradient-boosted tree classifier $h_c$ is trained on source data using the full measurement set $\mathbf{m}(x)$. The number of boosting iterations is selected from $\{100,200,400\}$ by source validation log loss. The model provider trains $h_c$ once and delivers it with the network, without requiring target access to source data. Abundant source positives support learning complex patterns.

\emph{Local recalibration.} At the target hospital, $h_c$ produces $\logit h_c(\mathbf{m}(x))$, which is recalibrated on $\Lset$ using a five-parameter logistic regression:
\begin{multline}
p^{\mathrm{B}}_c(x)=\sigma\bigl(\beta_0+\beta_1\tilde z_c(x)+\beta_2\logit h_c(\mathbf{m}(x))\\
+\beta_3\,a_{\mathrm{limb}}(x)+\beta_4\,a_{\mathrm{prec}}(x)\bigr),
\label{eq:borrowed}
\end{multline}
where $a_{\mathrm{limb}}$ and $a_{\mathrm{prec}}$ are the maximum QRS amplitudes over limb and precordial leads, respectively. They allow local recalibration of voltage criteria that may differ across hospitals due to devices and reading conventions. Inputs are standardized and the five coefficients are fitted with L2 regularization, keeping the number of locally estimated parameters small.

\emph{Enabling test.} We use five-fold stratified cross-validation on $\Lset$ to compare the log loss of logistic regression using only $\tilde z_c$ with that using all inputs in \eqref{eq:borrowed}. The borrowed score is enabled only if the mean log-loss improvement minus one standard error remains positive. Otherwise, the network output is retained. It is also retained when fewer than five positives or negatives are available.

\subsection{Equal-Weight Fusion}
\label{sec:fusion}

The two model scores differ in scale. We convert probabilities to logits and standardize them using the mean and population standard deviation of $\Uref$:
\begin{equation}
u^{\mathrm{A}}_c(x)=\frac{\logit p^{\mathrm{A}}_c(x)-\mu^{\mathrm{A}}_c}{\sigma^{\mathrm{A}}_c},\qquad
u^{\mathrm{B}}_c(x)=\frac{\logit p^{\mathrm{B}}_c(x)-\mu^{\mathrm{B}}_c}{\sigma^{\mathrm{B}}_c},
\end{equation}
The final score is their equal-weight average:
\begin{equation}
s_c(x)=\tfrac{1}{2}\,u^{\mathrm{A}}_c(x)+\tfrac{1}{2}\,u^{\mathrm{B}}_c(x).
\end{equation}
Standardization requires no labels. Equal weighting adds no parameters; because both scores already use $\Lset$, estimating weights from the same small labeled set risks substantial error with only a dozen positives. This is consistent with forecast-combination evidence that equal weights can outperform estimated weights in small samples~\cite{smith2009puzzle,claeskens2016puzzle}. Formally, the fusion belongs to the model-combination approaches used to update clinical prediction models~\cite{martin2018multimodel}.

\subsection{Alert Thresholds}
\label{sec:threshold}
Except for the all-$K$ fine-tuning baseline (Section~\ref{sec:baselines}), all methods use the same thresholding rule. For each finding $c$, we select the most permissive candidate threshold whose estimated false alarms do not exceed false-alarm budget $B$. Candidate thresholds are score quantiles on $\Uref$, corresponding to 120 geometrically spaced alert rates from 0.05\% to 60\%. For each candidate threshold $\tau$:

\begin{itemize}
\item the \emph{alert rate} $r(\tau)$ is the fraction of $\Uref$ ECGs evaluable for $c$ whose score is at least $\tau$; evaluability is determined by the data source and requires no labels;
\item the \emph{positive predictive value among alerts} is estimated on $\Cset$ with smoothing, $\widehat{\mathrm{PPV}}(\tau)=(n^{+}_{\tau}+1)/(n_{\tau}+2)$, where $n_{\tau}$ and $n^{+}_{\tau}$ are the numbers of alerted ECGs in $\Cset$ and of positives among them;
\item the \emph{estimated false alarms} are $\widehat{\mathrm{FP}}_{1000}(\tau)=1000\cdot r(\tau)\cdot\bigl(1-\widehat{\mathrm{PPV}}(\tau)\bigr)$.
\end{itemize}

The alert rate comes from an independent unlabeled reference sample, whereas PPV estimation requires the limited calibration labels.

\subsection{Implementation Details}
Gradient-boosted trees have depth 3 and a learning rate of 0.05; the network update uses Adam with L2 anchoring and BatchNorm statistics frozen at the source values. Apart from the network update and its five cross-fitting runs, CMA trains only small tabular models that finish within seconds on a CPU.

\section{Experimental Setup}
\label{sec:setup}

\subsection{Data and Preprocessing}
\emph{Data.} We use six 12-lead ECG sources (Table~\ref{tab:data}) and refer to each as a ``hospital'' for brevity: PTB-XL (Germany; 18,869 patients) as the \emph{source hospital}~\cite{wagner2020ptbxl}; SPH, collected by our team and publicly released~\cite{liu2022sph}, together with Shaoxing and Ningbo~\cite{zheng2020ningbo,zheng2022physionet} as \emph{development hospitals}; and Georgia and the China Physiological Signal Challenge 2018 (CPSC 2018, collected from 11 hospitals~\cite{liu2018cpsc}) as \emph{independent hospitals}~\cite{perezalday2020challenge}. CPSC 2018 comprises the original 6,877 and additional 3,453 records released in the PhysioNet/CinC Challenge 2020; SB and STach are labeled only in the additional records. The method was locked before the independent data were accessed. After the first run, duplicate waveforms, one unmapped CPSC 2018 code, and an alert-rate implementation that did not match its definition were corrected, and all methods were rerun with unchanged settings; the conclusions were unchanged.

\emph{Main findings.} We study five findings that automatic measurements can characterize, covering three types of diagnostic criteria: premature atrial and ventricular contractions (PAC, PVC; beat prematurity and morphology), sinus bradycardia and tachycardia (SB, STach; heart rate in sinus rhythm), and low QRS voltage (LQRSV; amplitude). CPSC 2018 has no LQRSV labels.

\emph{Preprocessing.} ECGs are resampled to 500~Hz, truncated to the first 10~s or zero-padded if shorter, arranged in PTB-XL lead order, and filtered using the same band-pass and notch filters as PTB-XL. SCP, AHA, and SNOMED CT codes are mapped to 21 common classes; a class is labeled in a source or sub-source whose records use its code, and ambiguous codes are treated as unlabeled. Byte-identical processed waveforms are deduplicated within each dataset. We keep each patient's earliest record in SPH and in PTB-XL when it is a target; Shaoxing and Ningbo provide one ECG per patient, and Georgia and CPSC 2018 provide no patient identifiers.
\begin{table}[!t]
\caption{Data Overview: Prevalence (\%) / Training Positives of the Five Main Findings}
\label{tab:data}
\centering
\footnotesize
\setlength{\tabcolsep}{2.2pt}
\begin{tabular}{@{}llrccccc@{}}
\toprule
Hospital & Role & Records & PAC & PVC & SB & STach & LQRSV \\
\midrule
PTB-XL & Src. & 21,799 & 1.8/318 & 5.3/915 & 2.9/509 & 3.8/661 & 0.8/145 \\
SPH & Dev. & 24,666 & 2.0/14 & 4.1/24 & 10.4/72 & 2.8/22 & 1.2/7 \\
Shaoxing & Dev. & 10,246 & 2.5/15 & 2.9/19 & 38.0/277 & 15.3/107 & 2.4/17 \\
Ningbo & Dev. & 34,904 & 3.0/24 & 3.1/27 & 36.3/251 & 16.3/126 & 2.3/14 \\
Georgia & Ind. & 10,250 & 6.2/39 & 3.5/30 & 16.1/107 & 12.2/91 & 3.6/28 \\
CPSC 2018 & Ind. & 9,671 & 7.0/51 & 8.5/51 & 1.3/0 & 8.6/19 & -- \\
\bottomrule
\end{tabular}
\\[2pt]
\parbox{\columnwidth}{\footnotesize Src.: source; Dev.: development; Ind.: independent. Training positives are counted among the 700 labels of $\Lset$ in one draw (PTB-XL: source training folds, 17,418 records).}
\end{table}

\subsection{Source Models}

We evaluate three architectures: ResNet (four residual stages, 64--256 channels), CRNN (convolutional layers, bidirectional GRU, and attention pooling), and inception1d (six Inception modules)~\cite{strodthoff2021ptbxl}. Models are trained on PTB-XL folds 1--8 and selected by macro AUROC on fold 9. Training uses AdamW for 30 epochs (learning rate $10^{-3}$, weight decay 0.05, batch size 64, cosine schedule). ResNet and CRNN use three seeds each and inception1d one, giving seven source models (fold-9 macro AUROC 0.940--0.951). All seven are used on development hospitals; five are used on independent hospitals. Reverse-transfer ResNet and CRNN models are trained on SPH with a patient-level 9:1 training-validation split.

\subsection{Baselines}
\label{sec:baselines}

All baselines use the same deployed network and label budget $K$:
\begin{itemize}
\item \emph{Full fine-tuning}: update all network parameters on $\Lset$ and set thresholds using $\Cset$.
\item \emph{All-$K$ fine-tuning}: update using all $K$ labels and set thresholds from five-fold cross-fitted scores.
\item \emph{Semi-supervised learning}: FixMatch~\cite{sohn2020fixmatch} and ECGMatch~\cite{zhou2024ecgmatch}; ECGMatch follows the authors' implementation, including teacher models, neighbor-based pseudo-labels, and label-correlation alignment. Both use $\Upool$.
\item \emph{Measurements as network inputs}: add CMA measurements to the network input and train end to end.
\item \emph{Active sample selection}: Core-set, BADGE, CLUE, LAMDA, and BAIT~\cite{sener2018coreset,ash2020badge,prabhu2021clue,hwang2022lamda,ash2021bait}, evaluated with frozen features.
\item \emph{Full-training-pool reference}: fine-tune on all labeled ECGs in the training candidate pool (several thousand per hospital), reporting results with oracle thresholds only.
\end{itemize}

\subsection{Protocol}

Half of each target-hospital dataset forms a fixed test set. The remainder is split 60\%/15\%/25\% into training-candidate, calibration-candidate, and unlabeled-reference ($\Uref$) pools. Each draw samples $0.7K$ and $0.3K$ records to form $\Lset$ and $\Cset$; unselected training-candidate records form $\Upool$. Main experiments use $K=1000$ and the main operating point $B=20$, with additional tests at $K=200,500$ and at the stricter operating point $B=5$. Each source-model--hospital pair uses 10 draws, shared across methods. Paired 95\% confidence intervals use 1,000 bootstrap replicates, resampling test ECGs and source-model--draw pairs as described in Section~\ref{sec:endpoint}.

\section{Results}
\label{sec:results}

Unless stated otherwise, results are macro-averaged over five findings at $K=1000$ (700 update and 300 calibration labels), $B=20$, and estimated thresholds. Each source-model--hospital pair has 10 draws; 95\% confidence intervals use paired bootstrap resampling.

\subsection{Headroom Left by Conventional Methods (RQ1)}

\emph{A detection gap remains between limited-label adaptation and the full-training-pool reference.}

\begin{figure}[!t]
\centering
\includegraphics[width=\columnwidth]{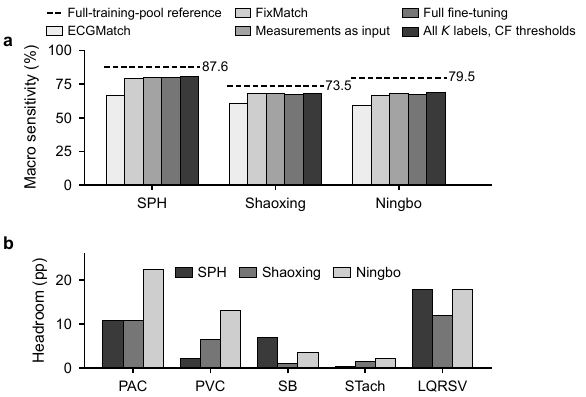}
\caption{Headroom left by conventional methods.
(a) Macro sensitivity of conventional methods with oracle thresholds; dashed lines indicate the full-training-pool reference (CF: cross-fitted). (b) Headroom of the full-training-pool reference
over full fine-tuning for each finding.}
\label{fig:headroom}
\end{figure}

\emph{Headroom.} The full-training-pool reference uses several thousand labels per hospital. Under oracle thresholds, it exceeds full fine-tuning with 700 labels by 7.6 [6.5, 8.8], 6.4 [5.2, 7.6], and 11.9 [11.0, 12.8] points at SPH, Shaoxing, and Ningbo. Most of this gap is in PAC and LQRSV (11--23 and 12--18 points, respectively), each with 7--24 local positives; SB and STach have less remaining headroom (Fig.~\ref{fig:headroom}b).

\emph{Conventional methods.} Table~\ref{tab:dev} and Fig.~\ref{fig:headroom}a compare five kinds of conventional approaches. Fine-tuning with all $K$ labels and cross-fitted thresholds improves on full fine-tuning by only 0.9--2.7 points; FixMatch is on par with full fine-tuning; the ECG-specific ECGMatch is 7--12 points lower; and feeding measurements as additional network inputs changes the result by less than one point. Active sample selection does not narrow the gap either: in the frozen-feature setting, Core-set is already close to the empirical ceiling of selection, and picking the best of 100 random candidate label sets in hindsight exceeds Core-set by only 0.1--1.1 points.

\emph{Why.} Pseudo-labeling builds on the network's confident predictions on unlabeled ECGs, which are rare for rare findings: at probability $\ge0.95$, the unlabeled pools contain on average only 1.1, 0.0, and 0.1 LQRSV candidates, whereas PVC has 89--180 candidates with 87\%--93\% precision. Measurement-input networks face a similar scarcity, because they must learn to use the new inputs from only 7--24 local positives of PAC or LQRSV.

\begin{table}[!t]
\caption{Macro Sensitivity (\%) and False Alarms per 1,000 ECGs on the Development Hospitals (Estimated Thresholds, $B=20$)}
\label{tab:dev}
\centering
\footnotesize
\setlength{\tabcolsep}{2.6pt}
\begin{tabular}{@{}lcccccc@{}}
\toprule
& \multicolumn{2}{c}{SPH} & \multicolumn{2}{c}{Shaoxing} & \multicolumn{2}{c}{Ningbo} \\
\cmidrule(lr){2-3}\cmidrule(lr){4-5}\cmidrule(l){6-7}
Method & Sens. & FP & Sens. & FP & Sens. & FP \\
\midrule
Full fine-tuning & 77.9 & 17.2 & 65.5 & 16.3 & 66.3 & 17.8 \\
All $K$ labels, CF thresh. & 80.6 & 19.7 & 66.4 & 15.8 & 67.5 & 17.4 \\
FixMatch$^\dagger$ & 78.0 & 17.6 & 65.8 & 14.8 & 65.9 & 17.5 \\
ECGMatch$^\dagger$ & 65.5 & 18.4 & 58.2 & 16.6 & 57.6 & 17.8 \\
Measurements as input$^\dagger$ & 78.5 & 17.4 & 66.1 & 14.6 & 66.7 & 17.3 \\
Locally learned score & 86.0 & 17.2 & 72.4 & 15.7 & 72.6 & 16.8 \\
Source-borrowed score & 87.8 & 17.6 & 72.0 & 16.1 & 74.1 & 17.1 \\
\textbf{CMA} & \textbf{88.9} & 17.4 & \textbf{75.3} & 15.6 & \textbf{75.3} & 16.8 \\
\bottomrule
\end{tabular}
\\[2pt]
\parbox{\columnwidth}{\footnotesize Means over seven source models $\times$ 10 draws. $^\dagger$Means over 20 (ECGMatch) or 25 source-model--draw pairs from three ResNet and one CRNN source models. CF: cross-fitted.}
\end{table}

\subsection{Where Measurement Knowledge Should Be Learned (RQ2)}
\label{sec:rq2}

\emph{The preferred learning location varies across findings and hospitals.}

\begin{figure}[!t]
\centering
\includegraphics[width=\columnwidth]{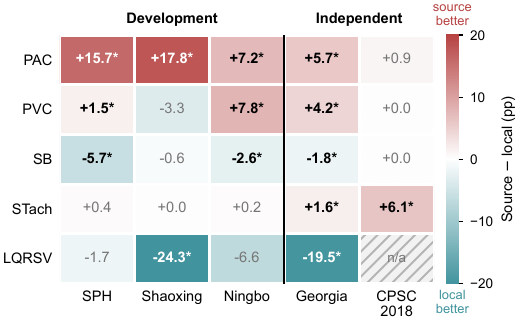}
\caption{Controlled comparison of learning locations: sensitivity of the source-borrowed score with $h_c$ trained at the source minus that with $h_c$ trained on local labels (percentage points); this local control differs from the locally learned score A. Red: source knowledge is better; teal: local knowledge is better. Asterisks and bold mark 95\% CIs that exclude zero (development hospitals: ResNet, 10 draws; independent hospitals: pooled over five source models $\times$ 10 draws). CPSC 2018 has no LQRSV labels.}
\label{fig:attribution}
\end{figure}

To isolate the effect of learning location, we compare the source-borrowed score with a control that keeps the measurements, learner, iteration grid, recalibration model, and enabling test fixed, but trains $h_c$ on local $\Lset$ using five-fold cross-fitted outputs (Fig.~\ref{fig:attribution}). Three patterns are observed:
\begin{itemize}
\item \emph{Few local positives and complex patterns.} Source learning improves PAC sensitivity, and the advantage shrinks as local positives increase: 17.8 and 15.7 points with 15 and 14 local positives (Shaoxing, SPH), 7.2 with 24 (Ningbo), 5.7 with 39 (Georgia), and 0.9 (CI including zero) with 51 (CPSC 2018). PAC combines prematurity, compensatory pause, and P-wave morphology, which source data with hundreds of positives can learn. PVC also favors source learning on SPH, Ningbo, and Georgia.

\item \emph{Hospital-specific criteria.} Local learning increases LQRSV sensitivity by 24.3 points on Shaoxing and 19.5 points on Georgia, with the same direction on Ningbo. Voltage thresholds may vary with devices and reading conventions. SB shows a similar local-learning direction on SPH, Ningbo, and Georgia.

\item \emph{Simple rules.} For STach, defined by heart rate in sinus rhythm, the two approaches are similar on the development hospitals; source learning performs better on CPSC 2018.
\end{itemize}

Because the two approaches use the same measurements, learners, recalibration models, and enabling tests, their differences are attributable to the location used to learn the mapping. The PAC trend links the source advantage to local positive counts, the LQRSV results point to cross-hospital differences in reading criteria, and the pattern holds on the locked independent hospitals.

\emph{Component analysis.} Removing one component of the source-borrowed score at a time shows that each contributes. Without $h_c$ the score loses 5--6 points (mainly on PAC), without the amplitude features it loses up to 5.7 points (mainly on LQRSV), and without the network output it loses up to 24.9 points, because sinus-rhythm findings rely on the network; the beat-level measurements matter little for $h_c$ overall.

\subsection{Main Results of CMA (RQ3)}

\emph{Combining source and local measurement knowledge improves macro sensitivity while maintaining comparable actual false alarms, with performance close to or better than either score alone across findings.}

\emph{Main results.} Table~\ref{tab:main} reports paired differences between CMA and each baseline. Across the three development hospitals (seven source models $\times$ 10 draws), CMA gains 9.0--11.0 points over full fine-tuning, 7.8--8.9 over all-$K$ fine-tuning, 2.7--2.9 over the local score, and 1.1--3.3 over the borrowed score; all paired 95\% CIs exclude zero. Actual false-alarm differences range from $-2.3$ to $+0.2$ per 1,000 ECGs. Under oracle thresholds, where every method satisfies the budget for each finding, CMA still gains 10.6, 9.4, and 9.1 points over full fine-tuning and 9.5, 8.1, and 7.8 points over all-$K$ fine-tuning (all 95\% CIs exclude zero); the improvement therefore holds under a common per-finding false-alarm budget. CMA also exceeds the full-training-pool reference on SPH and Shaoxing (90.6 vs.\ 87.6; 76.5 vs.\ 73.5).

\begin{table}[!t]
\caption{Paired Differences in Macro Sensitivity Between CMA and Each Method on the Development Hospitals (Percentage Points, 95\% CI)}
\label{tab:main}
\centering
\footnotesize
\setlength{\tabcolsep}{1.6pt}
\begin{tabular}{@{}lccc@{}}
\toprule
Comparison & SPH & Shaoxing & Ningbo \\
\midrule
Full fine-tuning & +11.0 [9.7,12.3] & +9.7 [8.1,11.4] & +9.0 [8.1,9.9] \\
All $K$ labels, CF & +8.2 [7.0,9.5] & +8.9 [7.2,10.6] & +7.8 [6.8,8.8] \\
FixMatch$^\dagger$ & +10.5 [9.0,12.2] & +9.0 [6.8,11.1] & +8.9 [7.7,10.1] \\
ECGMatch$^\dagger$ & +23.1 [20.9,25.5] & +16.6 [13.9,19.3] & +16.5 [15.0,18.0] \\
Meas.\ as input$^\dagger$ & +10.1 [8.7,11.7] & +8.8 [6.7,10.9] & +8.0 [6.9,9.2] \\
Locally learned & +2.9 [2.4,3.4] & +2.9 [2.0,3.7] & +2.7 [2.2,3.1] \\
Source-borrowed & +1.1 [0.5,1.7] & +3.3 [2.2,4.4] & +1.2 [0.6,1.8] \\
\bottomrule
\end{tabular}
\\[2pt]
\parbox{\columnwidth}{\footnotesize Pooled over seven source models $\times$ 10 draws; $^\dagger$paired on the source-model--draw pairs of Table~\ref{tab:dev}. Differences in actual false alarms per 1,000 ECGs (SPH/Shaoxing/Ningbo): full fine-tuning $+$0.2/$-$0.7/$-$1.0; all $K$ labels $-$2.3/$-$0.1/$-$0.6; locally learned $+$0.2/$-$0.1/0.0; source-borrowed $-$0.2/$-$0.5/$-$0.3. CF: cross-fitted thresholds.}
\end{table}

\emph{Per-finding false alarms and review workload.} Averaged over source models and draws, per-finding actual false alarms are 8.2--22.8 per 1,000 ECGs for CMA and 10.6--21.6 for full fine-tuning; values slightly above $B$ occur mainly for PAC and LQRSV for all methods, because few calibration positives limit threshold estimation. In ResNet experiments, counting distinct ECGs requiring review, CMA adds 8--19 reviewed ECGs per 1,000, most of which include at least one true-positive alert, and ECGs with only false alerts decrease on SPH.

\begin{figure}[!t]
\centering
\includegraphics[width=\columnwidth]{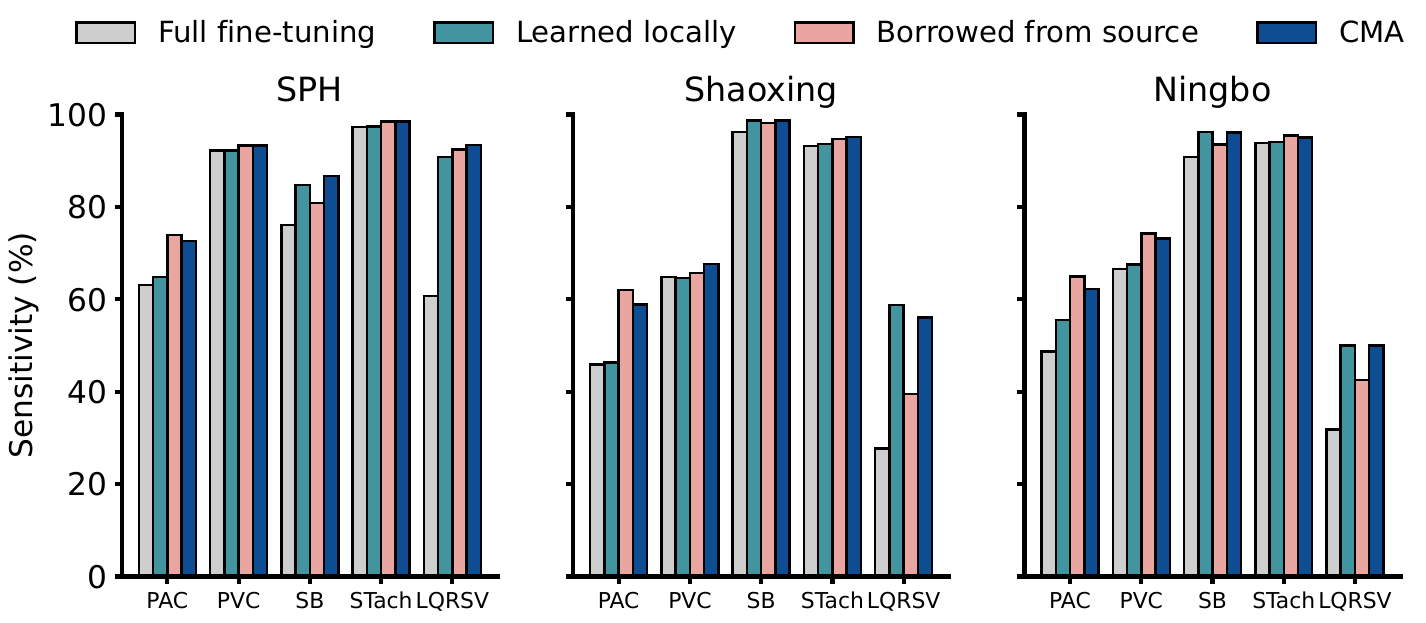}
\caption{Sensitivity per finding on the development hospitals (seven source models $\times$ 10 draws; estimated thresholds, $B=20$).}
\label{fig:perfinding}
\end{figure}

\emph{Per-finding results.} Fig.~\ref{fig:perfinding} confirms the complementary strengths identified in Section~\ref{sec:rq2}: the source-borrowed score performs better on PAC (62.0 vs.\ 46.3 on Shaoxing), whereas the locally learned score performs better on LQRSV (58.7 vs.\ 39.5). CMA approaches the stronger score on both (58.9 for PAC and 56.1 for LQRSV on Shaoxing). Across all 15 development hospital--finding pairs, CMA stays within 3.1 points of the stronger score and exceeds it in five, yielding higher macro sensitivity than either score alone. Compared with full fine-tuning, CMA improves LQRSV by 18.2--32.7 points and PAC by 9.5--13.6 points.

The borrowed score is enabled in 80--100\% of PAC draws and 60--89\% of LQRSV draws across the development hospitals and Georgia. On CPSC 2018, it is not enabled for SB, and the network-only option is selected in 80\% of draws, consistent with the source-versus-local patterns in Section~\ref{sec:rq2}. Applied with the enabling test to other findings not used in the method design (at least 30 test positives), the source-borrowed score changes macro sensitivity relative to the network by $+0.8$/$+0.1$/$+1.2$ points on SPH/Shaoxing/Ningbo, with sinus arrhythmia improving by about 13 points.

\begin{figure}[!t]
\centering
\includegraphics[width=\columnwidth]{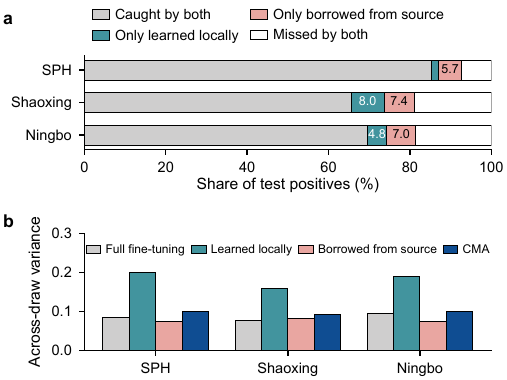}
\caption{Evidence for equal-weight fusion. (a) Detection of test positives by the two scores with oracle thresholds. (b) Variance of the standardized score of the same test ECG across labeling draws (averaged over ECGs).}
\label{fig:equalweight}
\end{figure}

\emph{Why equal-weight fusion works.} In ResNet experiments (10 draws), positives detected only by the local score account for 1.7--8.0\%, and those detected only by the borrowed score for 5.7--7.4\%; of the positives on which the two disagree, CMA detects 65--74\% (Fig.~\ref{fig:equalweight}a). Averaging also reduces across-draw score variance from 0.16--0.20 for the local score to 0.09--0.10, close to full fine-tuning (0.08--0.10), and reduces the standard deviation of sensitivity across draws from 3.0--3.4 to 2.2--2.9 (Fig.~\ref{fig:equalweight}b). Equal weights also avoid estimating extra parameters from scarce labels. Before the method was finalized, design alternatives were compared on the development hospitals (ResNet, 10 draws), with a prespecified rule that a candidate would replace equal-weight fusion only if it gained at least 1 point on at least two hospitals. Relative to CMA (SPH/Shaoxing/Ningbo), a per-finding division of knowledge changed macro sensitivity by $-1.7$/$-0.4$/$+0.2$ points, a single learner on full local measurements plus the source score by $-2.9$/$+0.2$/$-2.1$, a local score with the full measurement set by $-0.7$/$+1.3$/$-0.3$, and per-finding weights learned from the other two hospitals by $-0.1$/$+0.7$/$+1.2$; none met the rule. A negative control fusing the local score with an ordinary fine-tuned network changed the local score by only $-0.2$/$+0.6$/$-0.2$; ensembling alone therefore does not reproduce the gain of CMA, which requires the complementary source-borrowed score.

\subsection{Generalization (RQ4)}

\begin{figure}[!t]
\centering
\includegraphics[width=\columnwidth]{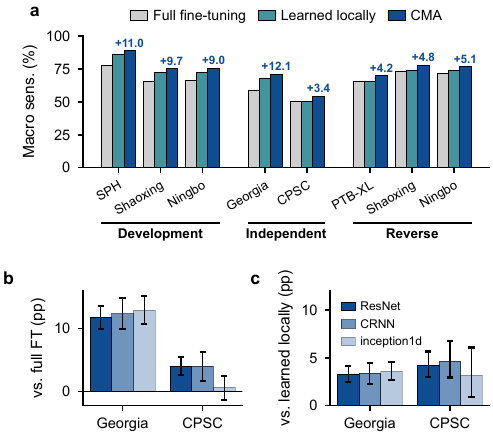}
\caption{Generalization (estimated thresholds, $B=20$). (a) Macro sensitivity on development, independent, and reverse-transfer (SPH as source) hospitals; numbers are gains of CMA over full fine-tuning. (b), (c) Gains of CMA over full fine-tuning and over the locally learned score on the independent hospitals by architecture (95\% CIs).}
\label{fig:generalization}
\end{figure}

\emph{The results are also confirmed on locked independent hospitals, under reverse transfer with source and target exchanged, and across three network architectures (Fig.~\ref{fig:generalization}).}

\emph{Independent hospitals.} Georgia and CPSC 2018 were evaluated after method locking (Table~\ref{tab:external}). CMA gains 12.1 and 3.4 points over full fine-tuning, with actual false-alarm differences of +1.4 and +0.2 per 1,000 ECGs, and 9.7 and 2.8 points under oracle thresholds; gains over the local score are 3.3 and 4.1 points. Under oracle thresholds, CMA exceeds all-$K$ fine-tuning by 9.3 and 2.2 points. On CPSC 2018, CMA matches the stronger source-borrowed score ($+0.1$ [$-1.0$, 1.3]). On Georgia, the largest per-finding gains over fine-tuning are for LQRSV and PAC (+33.5 and +13.3 points).

\begin{table}[!t]
\caption{Paired Differences in Macro Sensitivity Between CMA and Each Method on the Independent Hospitals (Percentage Points, 95\% CI)}
\label{tab:external}
\centering
\footnotesize
\setlength{\tabcolsep}{3pt}
\begin{tabular}{@{}lcc@{}}
\toprule
Comparison & Georgia & CPSC 2018 \\
\midrule
Full fine-tuning & +12.1 [10.7, 13.6] & +3.4 [2.1, 4.6] \\
All $K$ labels, CF thresholds & +12.5 [11.0, 14.0] & +7.7 [5.6, 9.7] \\
\quad same, oracle thresholds & +9.3 [7.6, 11.0] & +2.2 [0.4, 3.5] \\
Locally learned score & +3.3 [2.7, 4.0] & +4.1 [3.1, 5.1] \\
Source-borrowed score & +3.9 [2.8, 5.1] & +0.1 [$-$1.0, 1.3] \\
FixMatch (ResNet) & +13.0 [10.0, 15.9] & +4.5 [2.1, 6.9] \\
Meas.\ as input (ResNet) & +12.1 [9.4, 14.8] & +5.7 [3.8, 7.5] \\
ECGMatch (ResNet) & +18.6 [15.9, 21.3] & +6.8 [3.7, 9.9] \\
\bottomrule
\end{tabular}
\\[2pt]
\parbox{\columnwidth}{\footnotesize Five source models $\times$ 10 draws; four findings on CPSC 2018 (no LQRSV labels). Absolute macro sensitivity is shown in Fig.~\ref{fig:generalization}a. CF: cross-fitted.}
\end{table}

\emph{Reverse transfer.} With SPH as source and PTB-XL, Shaoxing, and Ningbo as targets (two source models $\times$ 10 draws), gains are 4.2--5.1 points over full fine-tuning and 2.9--4.3 over the local score; all 95\% CIs exclude zero (Fig.~\ref{fig:generalization}).

\emph{Network architectures.} The gain of CMA over the locally learned score is significant for every architecture on the development hospitals (ResNet 2.7--3.2, CRNN 2.7--3.1, inception1d~\cite{strodthoff2021ptbxl} 1.8--2.3 points) and on both independent hospitals ($+3.2$ to $+4.6$); over full fine-tuning it is 5.5--11.5 points on the development hospitals and significant in five of the six architecture--hospital pairs on the independent hospitals (Fig.~\ref{fig:generalization}b,c).

\subsection{Effects of the Label Budget and the False-Alarm Budget}
\label{sec:budgets}

\emph{The benefit of CMA grows with the label budget and persists under a stricter false-alarm budget.}

\begin{figure}[!t]
\centering
\includegraphics[width=\columnwidth]{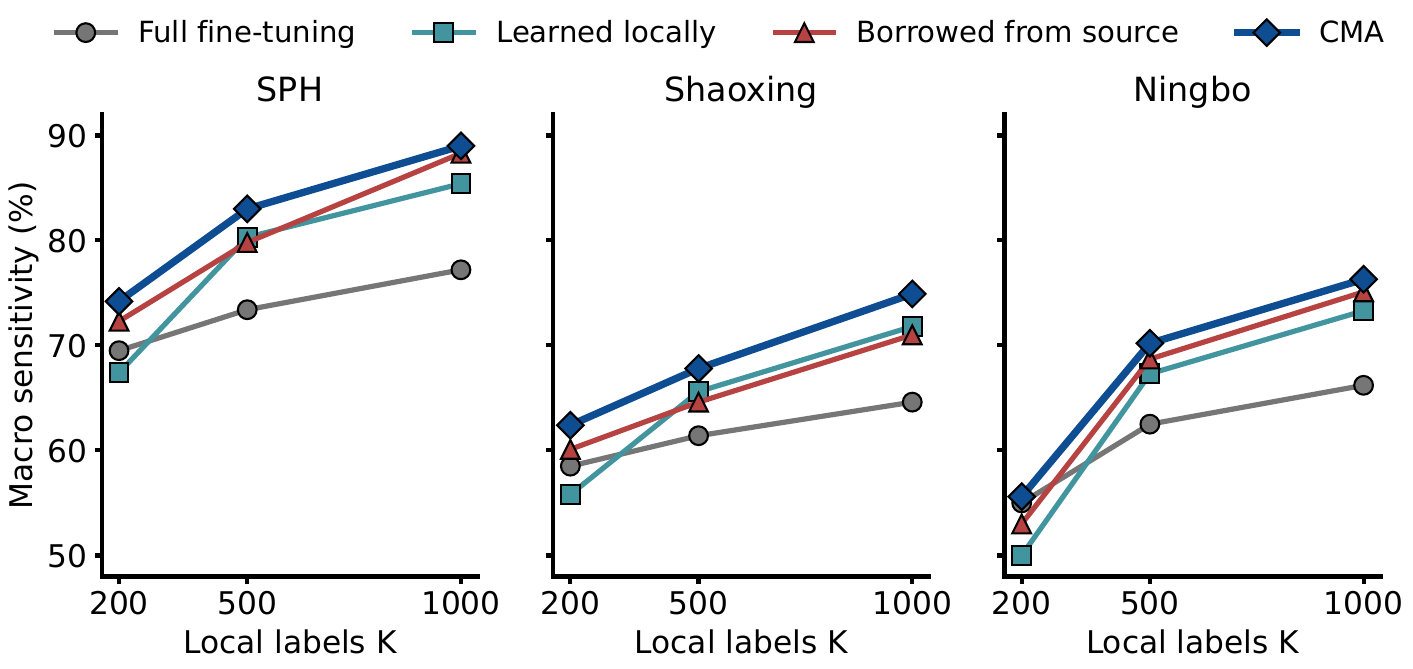}
\caption{Effect of the label budget: macro sensitivity for $K=200$, 500, and 1000 (ResNet, 10 draws; estimated thresholds, $B=20$).}
\label{fig:labelbudget}
\end{figure}

\emph{Label budget.} Fig.~\ref{fig:labelbudget} compares $K=200$, 500, and 1000 (ResNet, 10 draws). CMA is above both component scores at each budget; all 12 paired CIs at $K=200$ and 500 exclude zero. Gains over full fine-tuning are 3.9--4.8 points at $K=200$ on SPH and Shaoxing, and 6.5--9.6 at $K=500$ and 10.1--11.8 at $K=1000$ on all three hospitals. At $K=200$, the local score is below fine-tuning, consistent with overfitting under scarce labels, whereas CMA remains above full fine-tuning, indicating that equal-weight fusion improves robustness under very limited labels.

\emph{Stricter false-alarm budget.} At $B=5$, CMA gains over full fine-tuning are +8.8, +6.3, and +8.3 points, and gains over the local score are +5.2, +3.6, and +3.4 points on SPH, Shaoxing, and Ningbo. Under oracle thresholds, gains over all-$K$ fine-tuning with cross-fitted thresholds are 9.4, 4.9, and 7.2 points (seven source models $\times$ 10 draws).
\section{Discussion}
\label{sec:discussion}

\subsection{Where Measurement Knowledge Should Be Learned}

The preferred source of measurement knowledge varies by finding and hospital, on both the development and the locked independent hospitals (Section~\ref{sec:rq2}). Two observations link this pattern to local positive counts and to hospital-specific criteria. First, for PAC, which combines several measurements, the source advantage is generally smaller in hospitals with more local positives and is not significant on CPSC 2018, which has about 50. Second, the locally recalibrated amplitude terms of the borrowed score mainly benefit LQRSV, consistent with voltage criteria that differ across hospitals; for such findings, local labels are more reliable than source knowledge.

Because automatic measurements provide a common, label-free representation across hospitals, source-learned mappings can be transferred and recalibrated locally with few coefficients. CMA avoids choosing one knowledge source for all findings: local validation determines whether to enable the borrowed score, and equal-weight fusion combines it with the locally learned score. Without knowing in advance which score is stronger, CMA matched or exceeded the stronger score in macro sensitivity on every development and independent hospital, and stayed within 3.1 points of it for every finding on the development hospitals.

\subsection{Relation to Existing Methods}

\emph{Complementary to network-level adaptation.} CMA builds on the network update rather than replacing it, so it can in principle be added to any locally updated network, including foundation models pre-trained on large ECG corpora~\cite{li2025ecgfounder,mckeen2025ecgfm}; here it was evaluated on three architectures.

\emph{Relation to clinical prediction model updating.} The fusion resembles recalibration and model combination in clinical prediction~\cite{martin2018multimodel}; the contribution lies not in the combination rule but in identifying which two kinds of measurement knowledge to combine under false-alarm constraints.

\emph{Deployment cost and inspectability.} Beyond the network update and cross-fitting, CMA trains only small tabular models, and its enabling decisions, recalibration coefficients, and component scores are directly inspectable, allowing hospitals to audit model behavior before deployment.

\subsection{Limitations and Future Work}

This study uses retrospective database diagnoses without unified expert re-reading and analyzes the first 10~s of each ECG. CMA currently addresses findings covered by the available measurements; additional PR and QT intervals and electrical axis may extend its scope. Threshold estimation remains challenging when calibration labels are scarce, particularly under strict false-alarm budgets. Prospective studies are needed to assess performance and workload in clinical workflows.

\section{Conclusion}
\label{sec:conclusion}

This study addresses cross-hospital ECG adaptation with limited local labels and per-finding false-alarm constraints. Conventional adaptation methods leave a large gap for rare findings. Automatic physiological measurements complement network predictions, and the preferred source of measurement knowledge varies by finding and hospital: source knowledge benefits findings with few local positives, whereas local learning accommodates hospital-specific criteria. By combining both, CMA improves detection under the same false-alarm budget on development and locked independent hospitals, under reverse transfer, and across network architectures, providing an inspectable, label-efficient approach to cross-hospital adaptation of ECG classifiers.
\section*{Data Availability and Ethics}
PTB-XL, Chapman-Shaoxing/Ningbo, Georgia, and CPSC 2018 are publicly available on PhysioNet, and SPH is publicly available through its data descriptor~\cite{liu2022sph}. All data are de-identified and publicly released, so no additional ethical approval was required. Code will be made available upon publication.

\input{main.bbl}

\end{document}